\documentclass[11pt,a4paper]{article}
\usepackage[margin=2.5cm]{geometry}
\usepackage{graphicx}
\usepackage{multirow}
\usepackage{amsmath,amssymb,amsfonts}
\usepackage{amsthm}
\usepackage[title]{appendix}
\usepackage{xcolor}
\usepackage{textcomp}
\usepackage{manyfoot}
\usepackage{booktabs}
\usepackage{algorithm}
\usepackage{algorithmicx}
\usepackage{algpseudocode}
\usepackage{listings}
\usepackage{pgfmath}
\usepackage{mathtools}
\usepackage{stackengine}
\usepackage{hyperref} 
\usepackage{cleveref} 
\usepackage{csquotes}
\usepackage{microtype}
\usepackage{caption}
\usepackage{tabularx}
\usepackage{makecell}
\usepackage{adjustbox}
\usepackage[
  style=numeric-comp,       
  backend=biber,
  maxbibnames=3,  
  minbibnames=1,
  giveninits=true,
  url=false,
  doi=false,
  isbn=false,
  eprint=false,   
]{biblatex}

\renewbibmacro*{issue+date}{
  \setunit{\addcomma\space}
  \iffieldundef{issue}
    {\usebibmacro{date}}
    {\printfield{issue}
     \setunit*{\addspace}
     \usebibmacro{date}}
  \newunit}
  
\DeclareSourcemap{
  \maps[datatype=bibtex]{
    \map{
      \step[fieldsource=archiveprefix, fieldtarget=eprinttype]
    }
    \map[overwrite]{
      \step[fieldsource=eprinttype, matchi=\regexp{arxiv}, final]
      \step[typesource=misc, typetarget=article]
      \step[fieldset=journaltitle, fieldvalue={arXiv}]
    }
  }
}
\AtEveryBibitem{
  \clearfield{volume}
  \clearfield{number}
  \clearfield{pages}
  \clearfield{pagetotal}
  \clearfield{month}
  \clearfield{day}
  \clearfield{edition}
  \clearfield{series}
  \clearfield{note}
  \clearfield{addendum}
  \clearfield{issn}
  \clearlist{language}
  \clearfield{venue}
  \clearfield{eventtitle}
  \clearlist{publisher}
  \clearlist{location}
  \clearlist{organization}
  \clearlist{institution}
  \clearname{editor}
}
\renewbibmacro{in:}{}
\title{ESAR: How Entropy-Based Methods can improve Hallucination Detection in LLMs}
\author{Jasko Miebs$^*$, Falko Baustian\\[0.3em]
        \small CITlab, Institute of Mathematics, University of Rostock \\
        \small $^*$Corresponding author: \texttt{jasko.miebs@uni-rostock.de}}
\date{}
\newcommand{\NN}{\mathbb{N}}
\newcommand{\RR}{\mathbb{R}}

\newcommand{\entr}{H}
\newcommand{\SAR}{$\text{SAR}^*$}

\newcommand{\wordval}[3]{%
    \pgfmathtruncatemacro{\wordvalmix}{min(100,max(0,round(100*#2)))}%
    \def\stackalignment{c}
    \begingroup%
    \setlength{\fboxsep}{1.5pt}% 
    \stackunder[2pt]{%
        \colorbox{#3!\wordvalmix!white}{\strut\textbf{#1}}%
    }{%
        \tiny #2%
    }%
    \endgroup%
    \hspace{1pt}
}

\newtheorem{definition}{Definition}

\begin{document}

\maketitle

\abstract{
    \noindent Despite their strong performance across a wide range of tasks, Large Language Models (LLMs) are prone to hallucinations, i.e., plausible-sounding but incorrect outputs.
    Uncertainty Quantification aims to detect hallucinations by estimating the model's uncertainty in its generation.
    There exists a variety of methods in uncertainty quantification for LLMs, ranging from methods that require only a single generation to multi-round scores that examine variety over multiple outputs.
    Many methods are based on either the log-probabilities or the entropy values of the generated probability distributions for each token position.    
    A mathematical analysis of these quantities shows the advantages of entropy methods. We therefore propose the entropy-based single-round score TESAR and its multi-round extension ESAR. We compare our methods with state-of-the-art uncertainty scores and demonstrate that the performance of the considered methods is highly scenario-specific.}

\vspace{.5cm}
\noindent \textbf{Keywords:} Hallucination Detection, Uncertainty Quantification, Large Language Models
\newpage

\maketitle

\section{Introduction}

Large Language Models (LLM) have impressive capabilities, leaving an imprint on our everyday lives.
However, they tend to \textit{hallucinate} when \enquote{uncertain} in their response.
Hallucinating means producing plausible sounding responses that are either wrong, inconsistent or nonsensical \cite{filippovaControlledHallucinationsLearning2020b}.
This is especially problematic in critical domains like medicine, where reliability is a key requirement.
Furthermore, in agent-based systems a hallucination can trigger a cascade of subsequent actions, amplifying errors and leading to flawed decisions.
Hallucinations have multiple causes.
The primary challenge arises from limitations in the training data, including the presence of contradictions, informational gaps, and inconsistencies.
As the model has either internalized these contradictions or failed to acquire certain information, it will show increased uncertainty in these areas.
On the other hand, ambiguity in the prompt can also cause models to hallucinate.
Since there may not be one single correct answer to an insufficiently specified prompt, the model has to \enquote{guess}, which may lead to increased uncertainty \cite{liuUncertaintyQuantificationConfidence2025a}.\\
The field of \textit{Uncertainty Quantification} aims to develop methods that determine the uncertainty in a model's response.
Resulting \textit{uncertainty scores} can be used to detect hallucinations.
The objective is to develop scores that correlate with the quality of the generation.
In general, the methodology can be categorized by the information used by the score.
\textit{White-box methods} require some insight into the model and make use of either internal representations, i.e., they intercept information from the hidden layers, or they utilize the output distribution of a generation to compute a score.
\textit{Black-box methods} are required when the underlying model architecture is unavailable and use the input and output sequences only.
In this work, we focus on calculations on the distributions of model outputs, which are white-box methods.
We will address two different types of these methods based on the number of generations necessary for evaluating the uncertainty.
\textit{Single-round scores} require a single generation only.
\textit{Multi-round scores} use multiple generations for the same input prompt and rely on the comparison between generations, assessing variability.
Single-round scores are usually calculations on the model's output distributions and aggregate the token-level log-probabilities or entropies of the model's generation - for instance by taking their maximum, minimum, or average value. 
While the log-probabilities consider the probability of the most likely tokens, the entropy accounts for more information by accounting for all values of the underlying distribution.\\
Single-round scores are widely used as baselines across the literature to evaluate new scores and are being used since the introduction of the transformer 
architecture \cite{liuUncertaintyQuantificationConfidence2025a,vashurinBenchmarkingUncertaintyQuantification2025a,vaswaniAttentionAllYou}.
More advanced scores draw methodology from information theory and natural language processing to improve the score performance \cite{takayamaRelevantInformativeResponse2019a}.
Our work builds on another promising family of scores which is based on the relevance-shifted methodology introduced in the \enquote{Shifting Attention to Relevance} (SAR) paper \cite{duanShiftingAttentionRelevance2024a}.
The approach is especially interesting, as it establishes \textit{token relevance} to aggregate log-probabilities in a weighted manner. This ensures that semantically expressive tokens contribute more to the uncertainty score than less relevant ones.
Token relevance is used to assemble the single-round score \textit{TokenSAR} and its multi-round extension \textit{SAR}.
The SAR score utilizes the performance of TokenSAR for single generations and pairs it with a sentence-shifting mechanism.
The idea of sentence shifting is similar to the popular approach of semantic entropy, where responses are clustered semantically and the entropy is calculated over the joint probabilities of the clusters \cite{kuhnSemanticUncertaintyLinguistic2022}.
The SAR score has shown great performance in benchmarks like \texttt{lm-polygraph}, a benchmarking framework for uncertainty estimation in LLMs \cite{vashurinBenchmarkingUncertaintyQuantification2025a}.\\
This paper is structured as follows.
In \Cref{sec:logprob_vs_entropy}, we explore the difference between log-probability-based and entropy-based scores and introduce various clipping approaches for the entropy calculation. In \Cref{sec:entropy_sar}, we introduce the entropy-based score TESAR, see~\Cref{def:tesar}, and use it to assemble the multi-round method ESAR, see~\Cref{def:esar}. Both methods are build on TokenSAR and SAR, respectively, but utilize entropy instead of the log-probabilities.
In \Cref{sec:experiments}, we describe the experiments to compare the proposed scores against the SAR methods on various datasets and using different models to ensure reliable conclusions and study the findings from \Cref{sec:logprob_vs_entropy} empirically. In \Cref{sec:results}, we present the results of the experiments. The paper closes with a conclusion.

\subsection{Definitions}\label{subsec:defs}
In this section, we define fundamental notations and concepts that form the basis of many uncertainty scores for hallucination detection.\\
Let $V=\{v_1, v_2, \dots, v_z\},\ z\in\NN$, be the vocabulary of an LLM, i.e., the set of all tokens the model can process.
Further, let $V^i$ be the set of all sequences of $i$ tokens and $V^* = \bigcup_{N\in \NN}V^N$ the set of all possible sequences over $V$.
An LLM maps an input prompt $p\in V^*$ to a \textit{generation} $g=(P, s)$, where $P\in\RR^{N\times z}$ is a matrix containing the conditional discrete probability distribution over $V$ for all token positions in the generation of length $N$ and $s\in V^N$ is the generated token sequence.
Each row of $P$ represents a distribution $P_{i,\cdot}$ which is conditioned on the prompt $p$ and the previously generated distributions $P_{j, \cdot}$, $j=1,\dots,i-1$. 
This is due to the fact, that generative language models predict the next token based on the input, as well as the tokens that have been generated so far.
We define the generation space $G= \bigcup_{N\in \NN} \left(\RR^{N\times z}\times V^N\right)$, which contains all possible distributions and sequences.
An LLM can then be interpreted as a function $\mathcal{M}_\theta\colon V^*\to G$, where $\theta$ describes the entirety of the model parameters.\\\\
In general, an uncertainty score should reflect the model’s confidence in its output, where higher values signal greater uncertainty, while lower values indicate stronger confidence.
A \textit{single-round uncertainty score} $u_{single}\colon G\to[0,1]$ maps a single generation $g\in G$ to a value in $[0, 1]$. 
For some arbitrary sample size $K\in\NN$, a \textit{multi-round uncertainty score} $u_{multi}\colon G^K\mapsto[0,1]$ maps sampled model outputs $g_1,g_2,\dots,g_K\in G$ for the same input prompt to a value in $[0, 1]$.
For multi-round scores the model's temperature has to be chosen such that it causes sufficient variance in the samples.\\\\
\textit{Log-probabilities} and \textit{entropy} are core concepts for uncertainty quantification. 
They are the basic building blocks for various uncertainty scores.
In the following, we use the common abbreviation \textit{logprobs} for the negative log-probability of the most likely token.
We use versions scaled to $[0, 1]$ for both, logprobs and entropy, which improves the interpretability of the scores. 
For a discrete probability distribution $p_1, p_2,\dots, p_z\in[0, 1]$ over a vocabulary $V$, the normalized logprob is given by 
\begin{equation}
\label{eq:logprob}
\operatorname{logprob}(p_1,p_2,\dots,p_z) = -\frac{1}{\log(z)}\log(\max_{i=1,\dots,z}p_i),
\end{equation}
and the normalized entropy is given by 
\begin{equation}
\label{eq:entr}
    \entr(p_1,p_2,\dots,p_z)=-\frac{1}{\log(z)}\sum_{i=1}^z p_i\log(p_i).
\end{equation}
We can scale the logprobs to $[0,1]$ using this normalization factor since there exists $i=\operatorname{argmax}_{j=1,2,\dots,z} p_j$, so that $p_i\geq \frac{1}{z}$.
As the transformation $-\log(\cdot)$ is strictly monotone we have $\forall x\in [\frac{1}{z}, 1]\colon -\log(x)\in[0, \log(z)]$ and, thus, $\operatorname{logprob}(\cdot)\in [0, 1]$.
Entropy is bounded by $\log(z)$, see \cite{shannonMathematicalTheoryCommunication}, so we can use the same normalization factor $\frac{1}{\log(z)}$.
We will use both of these values to assemble uncertainty scores.
We remark that logprobs and entropy may differ across models due to the differences in vocabularies and training paradigms.\\\\
The considered uncertainty scores and some of the evaluation methods make use of \textit{semantic similarity measures}. 
A semantic similarity measure $\operatorname{sim}\colon V^*\times V^* \to [0, 1]$ maps two token sequences to a similarity score. 
A similarity score close to $1$ indicates that the sequences have the same meaning while a score close to $0$ indicates that they are very different. 
In practice, the similarity measure will usually be derived with a BERT encoder model, finetuned for this exact task~\cite{liuRoBERTaRobustlyOptimized2019a}.\\\\
We can also use the semantic similarity measure to calculate the (semantic) relevance of tokens in a sequence, as introduced in~\cite{duanShiftingAttentionRelevance2024a}.
For a given sequence of tokens $(w_1,\dots,w_N)\in V^*$, we define
$
    \mathcal{R}(w_i) = 1-\operatorname{sim}([w_1,\dots, w_{i-1}, w_i, w_{i+1},\dots, w_N], [w_1,\dots, w_{i-1}, w_{i+1},\dots, w_N])
$.
We then normalize the resulting values to obtain the \textit{token relevance} of a token $w_i$ by computing
$
\Tilde{\mathcal{R}}(w_i) = \frac{\mathcal{R}(w_i)}{\sum_{j=1}^N \mathcal{R}(w_j)}
$.
A visualized example for the relevance of tokens in a sequence is given in~\Cref{fig:relevance_weights}.

\begin{figure}[ht]
\centering
    \wordval{The}{0.041}{blue}
    \wordval{capital}{0.120}{blue}
    \wordval{of}{0.041}{blue}
    \wordval{France}{0.252}{blue}
    \wordval{is}{0.040}{blue}
    \wordval{Paris}{0.466}{blue}
    \wordval{.}{0.040}{blue}
    \caption{Possible relevance weights for tokens in a sequence. The tokens \enquote{capital}, \enquote{France} and \enquote{Paris} clearly define the meaning of the sentence, hence the comparatively high relevance. Tokens like \enquote{The}, \enquote{of}, \enquote{is} and \enquote{.} do not carry a lot of semantic weight.}
    \label{fig:relevance_weights}
\end{figure}
\section{Comparing Logprobs and Entropy}\label{sec:logprob_vs_entropy}
\begin{figure}[ht]
    \centering
    \includegraphics[width=0.5\linewidth]{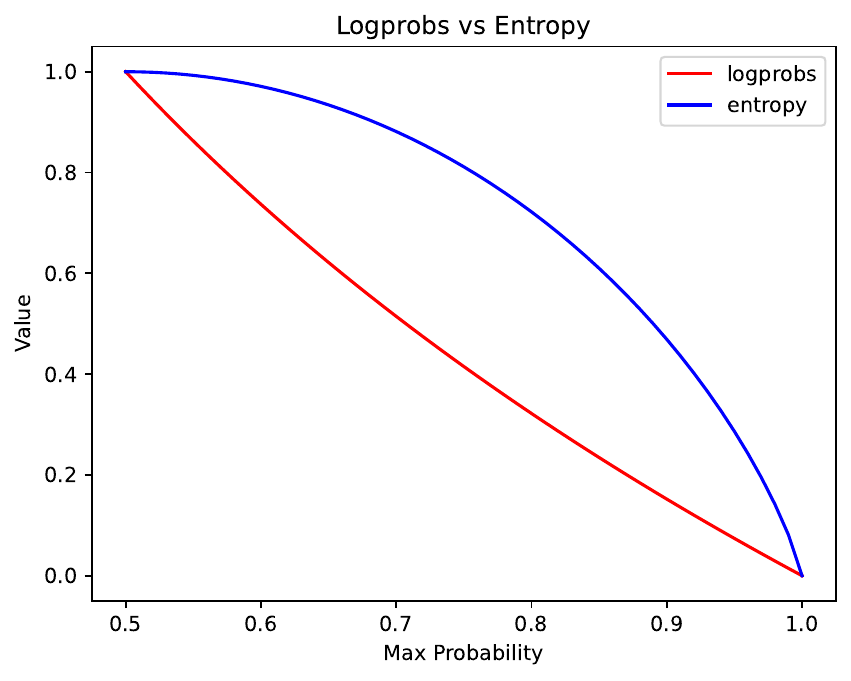}
    \caption{Comparison of normalized logprobs vs. normalized entropy of a Bernoulli distribution.
    The x-axis shows the highest probability in the distribution.}
    \label{fig:entr_lp}
\end{figure}

This section provides a comparative analysis of different scoring approaches. Single-round uncertainty scores can be broadly categorized into two classes:
one class contains convex combinations of the logprobs of a generated sequence while the other class contains convex combinations of the entropy values of the distributions for each token position in the output.
We want to explore the difference in entropy-based and logprob-based scores from a theoretical perspective.\\\\
\noindent Considering Shannon's original definitions of \textit{information content} and \textit{entropy} in~\cite{shannonMathematicalTheoryCommunication}, the logprobs are the information content of the most likely token of a distribution and describe how \enquote{surprising} the result is.
On the other hand, entropy quantifies the \enquote{uncertainty} of the underlying distribution.
Since entropy accounts for all tokens of a distribution instead of the most likely token only, entropy is expected to perform better in capturing uncertainty, as it uses more information.\\
Uniform distributions carry the most uncertainty since they give no basis for predicting one outcome over another.
Hence, to assess uncertainty, we aim to identify uniform distributions or those that are nearly uniform, referred to as flat distributions.
If most of the probability mass is concentrated on just a few tokens and the remaining probability mass is almost uniformly distributed, the distribution is a lot more uncertain than one in which all the probability mass is distributed among few tokens.
Logprobs ignore this information while entropy accounts for it.
For example, if we have two distributions $p=(0.8, 0.05, 0.05, 0.05, 0.05)$ and $q=(0.8, 0.2, 0, 0, 0)$, we get $\operatorname{logprob}(p)=\operatorname{logprob}(q)$ and $\entr(p)>\entr(q)$.
Both distributions have the same maximum probability. However, $q$ is relatively certain that either the predicted token at index $0$ or $1$ will be the correct one, whereas $p$ is flatter and therefore more uncertain. The difference is invisible when we only consider the logprobs, but it is captured by entropy, which makes entropy better suited for detecting flat distributions.\\\\
To gain an even better understanding of the logprobs and the entropy, we study the mathematical properties of both functions.
The logprob function consists of two subsequent mappings and a constant scaling factor, see \eqref{eq:logprob}. First, we have a mapping from $\mathbb{R}^z$ to $\mathbb{R}$ where the maximum value $x_{max}=\max\{x_1,x_2,\dots,x_z\}$ is chosen. Second, we take the negative logarithm of this value which is a convex mapping to $[0,1]$.
The entropy function given in \eqref{eq:entr} also maps from $\mathbb{R}^z$ to $[0, 1]$. By calculating the Hessian matrix of the mapping, we show that the matrix is negative definite and the entropy is concave as a mapping from $\mathbb{R}^z$ to $[0, 1]$. 
Hence, the entropy mapping is concave in all components, especially, for the component with maximum value $x_{max}$.
To visualize this difference, \Cref{fig:entr_lp} compares logprobs and entropy for a Bernoulli distribution.\\
As a consequence, both functions differ considerably in their penalizing strategies and, thus, represent a very different understanding of uncertainty.
While logprobs differentiate more among low values, entropy punishes decreases in high probabilities more drastically.

\noindent In our experiments, we observed that the token distributions tend to be sharply peaked, i.e., most of the probability mass is distributed on very few tokens, often just a single one.
Thus, a function with a steeper slope in the high-probability range is more sensitive to fluctuations in these few large probabilities and is therefore likely to outperform functions that are flatter in this range. 
We argue that the concave entropy has a steep slope for high probabilities, see \Cref{fig:entr_lp}, and is better suited than the logprobs to detect the variations in peaked distributions which are common in LLM outputs.\\\\
Based on our observations, we expect entropy-based scores to perform better compared to logprob-based scores.
In \Cref{sec:experiments}, we will describe experiments to compare scores that use logprobs and entropy to confirm this hypothesis empirically.

\subsection{Efficiency of Entropy Calculation}\label{subsec:efficiency_of_entropy}
The calculation of the logprobs is relatively fast because the maximum over the distribution is taken before applying the logarithm.
Since entropy calculation requires more complex computations, we have to account for the additional computational costs.
To derive the entropy, we have to sums up the products of probabilities and their logarithms over the whole distribution which is more expensive than the application of the logarithm to the maximum value after projecting, see \eqref{eq:logprob} and \eqref{eq:entr}.
Due to the large vocabularies of the models, the calculations for entropy case lead to increased computational overhead.\\\\
To keep the advantages of entropy and make its calculation more efficient, we introduce different clipping mechanisms for approximation.
This helps to drastically speed up entropy calculation.
Token probability distributions are usually peaked and contain most of the probability mass in few tokens.
\textit{Nucleus clipping} chooses the most likely tokens dynamically to guarantee that the approximation error is smaller than a fixed $\varepsilon_{\text{NC}}>0$. 
Another approach, that is even more efficient but less precise, is \textit{top-$k$ clipping}.
Here, entropy is calculated over the top-$k$ most likely tokens for a fixed $k$. 
\textit{Bucket clipping} improves the approximation and is applicable to both clipping methods.
In addition to the clipping, it collects the remaining probabilities in a \textit{bucket}, i.e., sums up these probabilities to one extra single joint probability.
This approach improves the approximation with almost no additional computational cost. 
More detailed descriptions of the clipping mechanisms and sharp approximation error bounds can be found in \Cref{app:entropy_clipping}.\\\\
The clipping methods provide an approximation of the entropy with a known error bound.
The approximated entropy still accounts for most of the probability mass of the distribution and thus contains more information than the logprobs.
We verified the low effects of clipping on entropy in experiments.
They have shown almost no difference in clipping versus no clipping, because the probability mass is concentrated in few tokens.
We were able to reduce the computation time considerably, when using clipped versions, compared to the regular entropy calculation.\\\\

\section{Combining Relevance and Entropy}\label{sec:entropy_sar}
Relevance-weighted scores perform well in benchmarks \cite{duanShiftingAttentionRelevance2024a, vashurinBenchmarkingUncertaintyQuantification2025a}.
However, to the best of our knowledge there only exist logprob-based variants of these scores.
As discussed in the previous section, entropy-based scoring methods incorporate a broader range of information and are therefore expected to perform well in the context of uncertainty quantification.
Hence, a natural next step to improve relevance-weighted scores is to replace logprobs by entropy.
The relevance-weighted single-round score $\operatorname{TokenSAR}(g) = \sum_{i=1}^N \Tilde{\mathcal{R}}\operatorname{logprob}(P_{i, \cdot})$ introduced in~\cite{duanShiftingAttentionRelevance2024a} is a convex combination of logprobs where the weights are determined by the semantic relevance of the respective token. From~\Cref{subsec:defs}, we recall that each distribution $P_{i,\cdot}$ is conditioned on the prompt $p$ and the previously generated distributions $P_{j, \cdot}$, $j=1,\dots,i-1$.\\
We introduce the single-round uncertainty score \textit{TokenEntropySAR} (TESAR) as an adaption of TokenSAR that uses entropy values instead of the logprobs

to leverage the advantages of entropy (\ref{eq:entr}).

\begin{definition}[TESAR]\label{def:tesar}
    For an input prompt $p\in V^*$ and a corresponding model output $g=(P, s)=\mathcal{M}_\theta(p)\in G$, we define
    \begin{align}\label{eq:tesar}
        \operatorname{TESAR}(g) &= \sum_{i=1}^N \Tilde{\mathcal{R}}(s_i)\entr(P_{i,\cdot}).
    \end{align}
\end{definition}

\noindent TokenSAR can be extended to the multi-round score \textit{SAR} by adding a sentence-shifting mechanism which uses similarity between generations, computed by using a semantic similarity measure, see~\cite{duanShiftingAttentionRelevance2024a}.
The core idea is to consider not only a generation's own uncertainty but also the uncertainty of similar generations, and to average this over all generation samples for a given input. Accordingly, the SAR score incorporates not only the TokenSAR score of a single generation but also the scores of similar generations for the same model input.
A temperature parameter for the score is used to control the shifting towards similar generations.
SAR is defined by
\begin{equation}\label{eq:sar}
    \operatorname{SAR}(g_1,g_2,\dots,g_K)= \frac{1}{K} \sum_{i=1}^K -\log\left[\exp(-x_i)+\frac{\sum_{j=1, j\neq i}^K g(s_i, s_j)\exp(-x_j)}{t}\right]
\end{equation}
with $x_i=\operatorname{TokenSAR}(g_i)$. 
The temperature parameter $t$ is set to $10^{-3}$ in the experiments in~\cite{duanShiftingAttentionRelevance2024a}, leading to a large influence of the similarity term. The idea of semantic grouping of outputs is close to the approach in~\cite{kuhnSemanticUncertaintyLinguistic2022} where generation samples are clustered semantically and entropy is applied on the resulting clusters.
A small temperature parameter $t$ provides a score close to the semantic entropy score introduced in~\cite{kuhnSemanticUncertaintyLinguistic2022}. 
The SAR score is among the top performing scores in~\cite{fadeevaLMPolygraphUncertaintyEstimation2023b}.\\
\noindent After examining the calculation of the original SAR through a mathematical lens, we find that the range of the score is strongly influenced by the temperature parameter $t$, which produces inconsistent values and makes the interpretation difficult.
For this reason, we establish $\mathit{SAR}^*$ as a more abstract version of the SAR score that keeps the score's original ideas. We apply a normalization over the sentence shifting and use a convex combination instead of the temperature parameter $t$ to define
\begin{align}\label{eq:sar*}
    \operatorname{SAR}^*(g_1, g_2, \dots, g_K)=\frac{1}{K}\sum_{i=1}^K \left[(1-\lambda)x_i + \lambda\frac{1}{K-1}\sum_{j=1, j\neq i}^K \operatorname{sim}(g_i,g_j)x_j\right]
\end{align}
with $x_i=\operatorname{TokenSAR}(g_i)$.
Notice, that our $\operatorname{SAR}^*$ score is normalized to the range of $[0, 1]$.
The original SAR given by~\eqref{eq:sar} uses the negative logarithm of the addends. We decided against this monotone transformation, to keep the values normalized. 
We argue, that if values need to be transformed, a suitable strictly monotone decreasing function $\varphi:[0, 1]\to[0, 1]$ can be chosen to map the addends to more convenient distributions.
Normalization also enables easier comparison with other scores.\\
We define the multi-round uncertainty score \textit{EntropySAR} (ESAR) by combining our entropy-based score TESAR defined in~\eqref{eq:tesar} with the $\operatorname{SAR}^*$ score given in~\eqref{eq:sar*}.

\begin{definition}[ESAR]\label{def:esar}
    For an input prompt $p\in V^*$ and $K$ corresponding model outputs $g_i=(P_i, s_i)\in G$, $i=1,\dots,K$, we set $y_i=\operatorname{TESAR}(g_i)$ and define
    \begin{align}
        \operatorname{ESAR}(g_1, g_2, \dots, g_K)=\frac{1}{K}\sum_{i=1}^K \left[(1-\lambda)y_i + \lambda\frac{1}{K-1}\sum_{j=1, j\neq i}^K\operatorname{sim}(g_i,g_j)y_j\right].
    \end{align}
\end{definition}

\section{Experiments}\label{sec:experiments}
We validate our methodology empirically using various models on different datasets and multiple evaluation approaches.
Our experimental setup is built similarly to the setup in \cite{duanShiftingAttentionRelevance2024a}.
Our general workflow for the evaluation of uncertainty scores is
\begin{enumerate}
    \item Inference, saving the logprobs and entropy values
    \item Calculating uncertainty scores and quality measures for each generation
    \item Evaluation of uncertainty scores using performance metrics
\end{enumerate}
All of the experiments run on local hardware, using an NVIDIA L40S GPU.

\subsection{Datasets}\label{subsec:datasets}
We use different datasets to test the scores.
The datasets represent different domains and also cause variation in generation lengths, which helps to evaluate the stability of uncertainty scores across different scenarios.
For short question answering, we use the TriviaQA dataset \cite{joshiTriviaQALargeScale2017a}.
TriviaQA is originally a reading comprehension dataset, but we adapt it into a simple question-answering task to probe the model's knowledge.
The dataset has previously been used in articles on uncertainty quantification which simplifies comparison with other methods \cite{duanShiftingAttentionRelevance2024a, kuhnSemanticUncertaintyLinguistic2022,vashurinBenchmarkingUncertaintyQuantification2025a}.
MedQA \cite{jinWhatDiseaseDoes2020}, is a dataset of medical board examination questions that is widely used in the field of uncertainty quantification and it tends to cause longer generations than TriviaQA.
As a third dataset, we use is SciQ \cite{SciQ}. The dataset contains questions from various fields of science. 
We infer 1000 samples from each dataset.

\subsection{Models}\label{subsec:models}
We use multiple open source model architectures and different model sizes to verify our results across different types of models.
We run the inference using \texttt{Qwen3.5-4B} and \texttt{Qwen3.5-9B} \cite{teamQwen35OmniTechnicalReport2026}.
Another architecture we use for inference is \texttt{Ministral3-8B} \cite{liuMinistral32026a}.
For the generation, we set \texttt{max\_new\_tokens=128} as in \cite{duanShiftingAttentionRelevance2024a}.
Since we want to evaluate multi-round uncertainty scores, we let the model generate $5$ responses for each input whereas the single-round scores are calculated on the first
generation.
To create variance in the sampled outputs, the model's temperature is set to $0.5$ as in \cite{duanShiftingAttentionRelevance2024a,kuhnSemanticUncertaintyLinguistic2022,vashurinBenchmarkingUncertaintyQuantification2025a}.
We use a $10$-shot prompt for TriviaQA and SciQ as in \cite{duanShiftingAttentionRelevance2024a,kuhnSemanticUncertaintyLinguistic2022}.
For MedQA we use a $5$-shot prompt, containing each answer letter once.

\subsection{Uncertainty Score Calculation}\label{subsec:score_params}
In \Cref{subsec:efficiency_of_entropy}, we discussed efficient entropy calculation methods.
However, entropy calculation not only poses a computational challenge during our experiments.
Storing the whole set of logits for each generation is also memory inefficient.
We addressed this issue by computing entropy during inference, eliminating the need to store logits for subsequent calculations.
To accelerate entropy calculation, we use top-$k$ bucket clipping for $k=1000$, which provides a good balance between speed up and controllable errors, see \Cref{app:entropy_clipping}.\\
After inference, we calculate the maximum probabilities for each token position in the generation, the entropy values of the distributions, and the scores for the generated sequence.
We use a finetuned version of the the RoBERTa-large cross encoder \cite{liuRoBERTaRobustlyOptimized2019a}, to derive the sentence similarity measure needed for the relevance weighting scores.
We run experiments with sentence shifting parameter $\lambda\in\{0.5, 0.7\}$ for \SAR and ESAR.
For the experiments with the SAR score, we keep the temperature $t=10^{-3}$ as in \cite{duanShiftingAttentionRelevance2024a}.\\\\
For the evaluation of the uncertainty scores, we use Rouge-L and AlignScore as semantic similarity measures to evaluate the quality of the generation based on the target labels of the dataset.
Rouge-L measures similarity by comparing the longest common subsequences \cite{linROUGEPackageAutomatic2004a}. Specifically, we use the F-measure of the Rouge-L score.
AlignScore uses another approach and checks if the reference is implied by the model generation \cite{zhaAlignScoreEvaluatingFactual2023a}.
This ensures that the model is not penalized for additional explanations accompanying the correct answer.

\subsection{Evaluation of UQ Scores}\label{subsec:eval_uq_scorest}
There exits no established standard for the evaluation of uncertainty scores which complicates the comparison of competing methods.
Thus, benchmarks like \texttt{lm-polygraph} are required to support a variety of evaluation methods.
In this work, we use two different approaches, obtained from existing literature \cite{fadeevaLMPolygraphUncertaintyEstimation2023b, kuhnSemanticUncertaintyLinguistic2022, vashurinBenchmarkingUncertaintyQuantification2025a}.\\
The first approach uses the Rouge-L F-measure as a quality measure and assigns a binary label for the generation based on a threshold.
We consider threshold values of $0.3$ and $0.5$ as in \cite{duanShiftingAttentionRelevance2024a, kuhnSemanticUncertaintyLinguistic2022}.
We evaluate the uncertainty score as a predictor against these labels and compute the AUROC \cite{bradleyUseAreaROC1997a}.\\
The second approach makes use of the rejection verification curves introduced in \cite{malininUncertaintyEstimationDeep2019a}.
This score computes the area between the rejection curve of the uncertainty score and the rejection curve of an ideal uncertainty score that is directly correlated with the quality of the generation.
The resulting area is called the prediction rejection ratio (PRR).
The quality measure used in the PRR evaluation method is the AlignScore and its main advantage is that it does not depend on any hyperparameter.
Hence, we do not have to choose any threshold.
The PRR evaluation approach is described more precisely in~\Cref{sec:eval_of_uncertainty_scores}.

\section{Results}\label{sec:results}
In our experiments, we compared the uncertainty scores TokenSAR, TESAR, SAR, $\operatorname{SAR}^*$, and ESAR, discussed in~\Cref{sec:entropy_sar}, and we also computed the mean logprobs and mean entropies as baseline scores. The results for the TriviaQA dataset are presented in \Cref{tab:triviaqa}. The the results for the MedQA dataset are displayed in~\Cref{tab:medqa} and the results for the SciQ dataset are shown in~\Cref{tab:sciq}. From each dataset, we used 1000 samples and generated 5 responses for the multi-round scores. The datasets are described in~\Cref{subsec:datasets}.
For the evaluation of the uncertainty scores, we used Rouge-L AUROC with different thresholds and the AlignScore-based PRR, see~\Cref{subsec:eval_uq_scorest}.
The two methods show good overall agreement, though the PRR exhibits slightly greater differentiation and spans a broader range of values.

\begin{table}[ht]
\centering
\begin{adjustbox}{max width=\linewidth}
\begin{tabular}{lccccccccc}
\toprule
Score & \multicolumn{3}{c}{AUROC$_{0.3}$} & \multicolumn{3}{c}{AUROC$_{0.5}$} & \multicolumn{3}{c}{PRR} \\
\cmidrule(lr){2-4} \cmidrule(lr){5-7} \cmidrule(lr){8-10}
 & Qwen3.5-4B & Qwen3.5-9B & Ministral-3-8B & Qwen3.5-4B & Qwen3.5-9B & Ministral-3-8B & Qwen3.5-4B & Qwen3.5-9B & Ministral-3-8B \\
\midrule
Mean logprob & 0.708 & 0.752 & \underline{0.855} & 0.752 & 0.770 & \underline{0.859} & 0.543 & 0.595 & \underline{0.752} \\
Mean entropy & \textbf{0.733} & \textbf{0.778} & \textbf{0.872} & \textbf{0.767} & \textbf{0.785} & \textbf{0.861} & \textbf{0.637} & \textbf{0.672} & \textbf{0.759} \\
TokenSAR & \underline{0.726} & 0.760 & 0.844 & \textbf{0.767} & 0.777 & 0.851 & 0.552 & 0.605 & 0.721 \\
TESAR & 0.719 & \underline{0.771} & 0.844 & \underline{0.759} & \underline{0.780} & 0.840 & \underline{0.613} & \underline{0.657} & 0.702 \\
\cmidrule{1-10}
SAR & 0.714 & 0.754 & 0.822 & 0.740 & 0.759 & 0.820 & 0.553 & 0.610 & 0.689 \\
\SAR ($\lambda=0.5$) & 0.706 & 0.738 & 0.825 & 0.753 & 0.758 & 0.834 & 0.524 & 0.575 & 0.703 \\
\SAR ($\lambda=0.7$) & 0.684 & 0.718 & 0.802 & 0.735 & 0.740 & 0.815 & 0.489 & 0.546 & 0.681 \\
ESAR ($\lambda=0.5$) & 0.685 & 0.744 & 0.816 & 0.730 & 0.755 & 0.814 & 0.570 & 0.620 & 0.670 \\
ESAR ($\lambda=0.7$) & 0.649 & 0.717 & 0.781 & 0.698 & 0.729 & 0.781 & 0.511 & 0.577 & 0.630 \\
\bottomrule
\end{tabular}
\end{adjustbox}
\caption{Evaluation of uncertainty scores on the TriviaQA dataset}
\label{tab:triviaqa}
\end{table}

\begin{table}[ht]
\centering
\begin{adjustbox}{max width=\linewidth}
\begin{tabular}{lccccccccc}
\toprule
Score & \multicolumn{3}{c}{AUROC$_{0.3}$} & \multicolumn{3}{c}{AUROC$_{0.5}$} & \multicolumn{3}{c}{PRR} \\
\cmidrule(lr){2-4} \cmidrule(lr){5-7} \cmidrule(lr){8-10}
 & Qwen3.5-4B & Qwen3.5-9B & Ministral-3-8B & Qwen3.5-4B & Qwen3.5-9B & Ministral-3-8B & Qwen3.5-4B & Qwen3.5-9B & Ministral-3-8B \\
\midrule
Mean logprob & \underline{0.713} & \underline{0.711} & 0.731 & \underline{0.726} & \underline{0.728} & \underline{0.750} & \textbf{0.568} & \textbf{0.650} & \underline{0.592} \\
Mean entropy & 0.662 & 0.661 & 0.720 & 0.670 & 0.679 & 0.729 & 0.478 & 0.580 & 0.534 \\
TokenSAR & 0.683 & 0.686 & \textbf{0.735} & 0.700 & 0.704 & \textbf{0.751} & \underline{0.559} & \underline{0.623} & \textbf{0.594} \\
TESAR & 0.621 & 0.629 & 0.718 & 0.633 & 0.652 & 0.723 & 0.439 & 0.527 & 0.522 \\
\cmidrule{1-10}
SAR & \textbf{0.744} & \textbf{0.738} & 0.720 & \textbf{0.744} & \textbf{0.744} & 0.727 & 0.517 & 0.600 & 0.516 \\
\SAR ($\lambda=0.5$) & 0.654 & 0.668 & \underline{0.732} & 0.676 & 0.690 & \textbf{0.751} & 0.531 & 0.608 & \underline{0.592} \\
\SAR ($\lambda=0.7$) & 0.631 & 0.655 & 0.728 & 0.656 & 0.679 & 0.748 & 0.506 & 0.594 & 0.588 \\
ESAR ($\lambda=0.5$) & 0.554 & 0.590 & 0.687 & 0.570 & 0.615 & 0.691 & 0.324 & 0.466 & 0.467 \\
ESAR ($\lambda=0.7$) & 0.510 & 0.566 & 0.661 & 0.529 & 0.591 & 0.666 & 0.229 & 0.417 & 0.421 \\
\bottomrule
\end{tabular}
\end{adjustbox}
\caption{Evaluation of uncertainty scores on the MedQA dataset}\label{tab:medqa}
\end{table}

\noindent In general, all considered uncertainty scores show a similar performance and the specific results are strongly dataset-depend.
On TriviaQA, mean entropy consistently performs best, while on MedQA, the original SAR score performs best. On SciQ, mean logprobs and mean entropy achieve the best results.\\
When comparing the original SAR to our modification \SAR, we observe again that the performance is highly dataset-specific. 
The original SAR performs better on MedQA, whereas \SAR achieves better results on SciQ. On TriviaQA, both methods show similar performance.\\
The multi-round scores \SAR and ESAR both perform better for $\lambda=0.5$ than for $\lambda=0.7$, and an even better performance is shown by their single-round counterparts TokenSAR and TESAR (corresponding to $\lambda=0$), respectively. On the other hand, \SAR and ESAR are also outperformed by the original SAR score in some cases. However, since the temperature $t$ in SAR, see \eqref{eq:sar}, is set to $10^{-3}$, the score mainly uses sequence similarity and barely considers the score of the generation itself.
Among the scores discussed in this work, it is the one, that utilizes multiple generations the most. Overall, there is only a small difference between single-round and multi-round scores.
This is likely due to relatively short generations, since the multi-round scoring excels when there is a bigger semantic variance across the genration samples.\\
In general, relevance weighting should increase score performance but we could not consistently prove this conjecture across all experiments. This may also be due to the relatively short generations.

\begin{table}[ht]
\centering
\begin{adjustbox}{max width=\linewidth}
\begin{tabular}{lccccccccc}
\toprule
Score & \multicolumn{3}{c}{AUROC$_{0.3}$} & \multicolumn{3}{c}{AUROC$_{0.5}$} & \multicolumn{3}{c}{PRR} \\
\cmidrule(lr){2-4} \cmidrule(lr){5-7} \cmidrule(lr){8-10}
 & Qwen3.5-4B & Qwen3.5-9B & Ministral-3-8B & Qwen3.5-4B & Qwen3.5-9B & Ministral-3-8B & Qwen3.5-4B & Qwen3.5-9B & Ministral-3-8B \\
\midrule
Mean logprob & 0.655 & 0.714 & \textbf{0.803} & 0.739 & \textbf{0.775} & \textbf{0.806} & 0.337 & 0.478 & \textbf{0.613} \\
Mean entropy & \textbf{0.682} & \textbf{0.724} & 0.789 & 0.727 & 0.747 & 0.765 & \textbf{0.429} & \textbf{0.546} & 0.592 \\
TokenSAR & 0.674 & 0.720 & \underline{0.795} & 0.746 & 0.772 & \underline{0.799} & 0.357 & 0.491 & \underline{0.603} \\
TESAR & 0.679 & \underline{0.721} & 0.762 & 0.720 & 0.742 & 0.744 & 0.413 & 0.510 & 0.549 \\
\cmidrule{1-10}
SAR & 0.630 & 0.668 & 0.708 & 0.656 & 0.692 & 0.674 & 0.334 & 0.426 & 0.450 \\
\SAR ($\lambda=0.5$) & 0.672 & 0.716 & 0.777 & \textbf{0.755} & \underline{0.774} & 0.795 & 0.353 & 0.483 & 0.598 \\
\SAR ($\lambda=0.7$) & 0.668 & 0.711 & 0.757 & \underline{0.754} & 0.772 & 0.785 & 0.346 & 0.473 & 0.585 \\
ESAR ($\lambda=0.5$) & \underline{0.681} & \underline{0.721} & 0.728 & 0.732 & 0.748 & 0.731 & \underline{0.416} & \underline{0.512} & 0.532 \\
ESAR ($\lambda=0.7$) & 0.675 & 0.713 & 0.691 & 0.731 & 0.743 & 0.710 & 0.405 & 0.503 & 0.501 \\
\bottomrule
\end{tabular}
\end{adjustbox}
\caption{Evaluation of uncertainty scores on the SciQ dataset}\label{tab:sciq}
\end{table}

\noindent There was no notable difference between logprobs-based and entropy-based scores, contrary to our expectations from \Cref{sec:logprob_vs_entropy}.
Since entropy considers the entire probability distribution, it captures more information than the logprobs but is also more susceptible to noise in the distribution's tails. Logprobs-based methods neglect these tails and are thus more robust when the distribution is noisy.
However, entropy-based scores performed best in several of our experiments, suggesting that the additional information can still be beneficial and improve scores for certain models and tasks. We therefore argue that uncertainty scoring methods should be evaluated specifically for each task and model, as different methods work best in different scenarios.
\section{Conclusion}\label{sec:conclusion}
We studied the basic mathematical properties of logprobs and entropy and
proposed the hypothesis that entropy-based methods are well suited for uncertainty quantification. 
We modified the SAR score to improve its interpretability and introduced new methods
TESAR and ESAR that use entropy for better and more stable performance. 
Stable scores that are easy to interpret will likely find more acceptance and wider use, leading to more reliable LLM applications. 
Other contributions of this work are the mathematical formalization of entropy clipping, the introduction of sharp bounds for the different clipping approaches and the formal description of the PRR evaluation methodology found in the appendix.\\\\
We attempted to empirically show improvement of methods by using entropy over logprobs.
The experiments have demonstrated that entropy can improve uncertainty scores in some cases but does not lead to consistent improvement over all scenarios. Some dataset-model-combinations benefit from the use of entropy-based scores, for others these methods can underperform by picking up on noise. We also observed that short generations do not work well with relevance weighting. In our experiments, all considered uncertainty scores perform similarly, with no score consistently outperforming the others. We see this as an indication that it may be difficult to improve uncertainty estimation based solely on the model's output distribution. In practice, uncertainty methods must be chosen with careful consideration of the respective task and model.\\\\
Future work could explore approaches for uncertainty quantification that go beyond output distributions. A promising direction is the analysis of internal representations, which may provide deeper insight into uncertainty in LLMs \cite{chuangLookbackLensDetecting2024a,sriramananLLMCheckInvestigatingDetection2024}.
Another direction is computation of entropy over the entire output distribution. First attempts have been made previously in by calculating predictive entropy \cite{kadavathLanguageModelsMostly2022}. 
However, precisely calculating the entropy of a sequence of conditional distributions over big vocabularies is difficult, since the state space explodes with growing generation length, leading to an increase in complexity that is difficult to control.

\section*{Acknowledgment} 
This work received funding from the European Union through the European Regional Development Fund within the framework of the state Mecklenburg-Vorpommern funding programme, under reference number TBI-1-118-W-036.

\appendix
\numberwithin{equation}{section}
\renewcommand{\theequation}{\thesection\arabic{equation}}

\printbibliography

\newpage
\begin{appendices}

\section{Entropy Clipping}\label{app:entropy_clipping}

For the entropy calculation, we provide sharp bounds for the approximation error of different clipping mechanisms.\\

\noindent Let $p_1,p_2,\dots,p_n\in[0,1]$ be a discrete probability distribution over a vocabulary $V$ of size $n\in\NN$.
Further, let $p_{i_1}, p_{i_2}, \dots, p_{i_n}$ be a permutation of these probabilities, such that $p_{i_j}\geq p_{i_{j'}}$ for any $j<j'$.
For this distribution,
we want to approximate the error between the entropy $\entr$ given by \eqref{eq:entr} and the clipped entropy
\begin{equation*}
    \entr_k = -\frac{1}{\log(n)}\sum_{j=1}^{k} p_{i_j} \log(p_{i_j}) = \frac{1}{\log(n)}\sum_{j=1}^{k} p_{i_j} \log\left(\frac1{p_{i_j}}\right).
\end{equation*}
We estimate
\begin{align*}
    |\entr-\entr_k| &= \frac{1}{\log (n)} \Bigg|\sum_{j=k+1}^{n} p_{i_j} \log\left(\frac1{p_{i_j}}\right)\Bigg|
    = \frac{\sum\limits_{j=k+1}^{n}p_{i_j}}{\log (n)} \sum_{j=k+1}^{n} \frac{p_{i_j}}{\sum\limits_{j=k+1}^{n}p_{i_j}} \log\left(\frac1{p_{i_j}}\right) \\
    &\stackrel{\text{(JI)}}{\leq} \frac{\sum\limits_{j=k+1}^{n}p_{i_j}}{\log (n)}  \log\Biggl(\sum_{j=k+1}^{n}\frac{p_{i_j}}{\sum\limits_{j=k+1}^{n}p_{i_j}}\frac1{p_{i_j}}\Biggr)
    = \frac{\sum\limits_{j=k+1}^{n}p_{i_j}}{\log (n)}  \log\Bigg(\frac{n-k}{\sum\limits_{j=k+1}^{n}p_{i_j}}\Bigg),
\end{align*}
where we use Jensen's Inequality (JI) for the concave logarithm function. We set $\delta= \sum_{j=k+1}^{n}p_{i_j}$ to obtain
\begin{align}\label{ineq:clipp}
    |\entr-\entr_k| &\leq \frac{\delta}{\log (n)} \Big(\log(n-k) + \log\Big(\frac{1}{\delta}\Big)\Big)=:f_C(\delta).
\end{align}
This upper bound is sharp since equality holds if we assume that the $p_{i_j}$ for $j\geq k+1$ are uniformly distributed over $\delta$, i.e., $p_{i_j}=\delta/(n-k)$ for $j\geq k+1$.
We further observe that $f_C(\delta)$ is strictly monotonically increasing for $\delta\in[0,\mathrm{e}^{-1}]$ and converges to $0$ for $\delta\to0$.\\\\
With top-$k$ clipping, the entropy is approximated by $\entr_k$ for a fixed $k$ where a bound for the approximation error is given by \eqref{ineq:clipp}.\\ 
For nucleus clipping, we fix a bound $\varepsilon_{\text{NC}}>0$ for the approximation error and choose $k$ dynamically such that $\sum_{j=1}^kp_{i_j}\geq1-\delta_{\text{NC}}$ for a $\delta_{\text{NC}}>0$ with
$f_C(\delta_{\text{NC}}) < \varepsilon_{\text{NC}}$. Such a $\delta_{\text{NC}}$ exists since $f_C(\delta_{\text{NC}})\to0$ for $\delta_{\text{NC}}\to0$. We get $\delta=\sum_{j=k+1}^np_{i_j}\leq\delta_{NC}$ and $|\entr-\entr_k|\leq f_C(\delta)\leq f_C(\delta_{\text{NC}}) < \varepsilon_{\text{NC}}$ due to \eqref{ineq:clipp} and the monotonicity of $f_C$.\\\\
With the bucket clipping approach, we pool the clipped probabilities
\begin{equation*}
    \entr_k^{\text{B}} = -\frac{1}{\log(n)}\sum_{j=1}^{k} p_{i_j} \log\left(\frac1{p_{i_j}}\right) - \frac{1}{\log n}\sum_{j=k+1}^{n} p_{i_j} \log\left(\sum_{j=k+1}^{n}p_{i_j}\right).
\end{equation*}
For $\delta= \sum_{j=k+1}^{n}p_{i_j}$, we have $\entr_k^{\text{B}} = \entr_k + \delta\log(1/\delta)/\log(n)$ and obtain a sharp upper bound for the approximation error
\begin{equation*}
    |\entr-\entr_k^{\text{B}}| \leq \frac{\delta}{\log (n)} \Big(\log(n-k) + \log\Big(\frac{1}{\delta}\Big)\Big) - \frac{1}{\log n}\delta\log\Big(\frac{1}{\delta}\Big) = \frac{\log(n-k)}{\log (n)}\,\delta.
\end{equation*}
For fixed $\varepsilon>0$, we have $|\entr-\entr_k^{\text{B}}|<\varepsilon$ for any $k$ with $\sum_{j=1}^{k}p_{i_j}>1-\frac{\log(n)}{\log(n-k)}\,\varepsilon$.

\section{Evaluation of Uncertainty Scores}\label{sec:eval_of_uncertainty_scores}
\subsection{Evaluation by truthing via Rouge-L}\label{subsec:truthing}
One of the methods we use to evaluate uncertainty scores is truthing by Rouge-L score.
Therefore, we consider the reference $r$ for input prompt $p$ and the generation $g=(P, s)$.
For some threshold $t_{\text{Rouge}}$, we decide
\begin{align*}
    label(g)=
    \begin{cases}
        1, & \text{if } \operatorname{Rouge-L}(s, r) \geq t_{\text{Rouge}}\\
        0, & \text{otherwise.}
    \end{cases}
\end{align*}

\noindent We can then consider the uncertainty score as a prediction of the label.
The metric we use for the final evaluation is the area under the receiver operating characteristic curve (AUROC), \cite{bradleyUseAreaROC1997a}.

\subsection{The Rejection Verification Curve and PRR}\label{subsec:rvandprr}

The Prediction Rejection Ratio (PRR) has been introduced in~\cite{malininIncorporatingUncertaintyDeep2017a} and used for uncertainty score evaluation in~\cite{vashurinBenchmarkingUncertaintyQuantification2025a}.
It compares the uncertainty score to an ideal \textit{oracle} score, which is directly correlated to the quality of a generation.
Since our scores are similar, we wanted to evaluate them using the same performance measure. 
However, we found no mathematical formulation of the PRR.
This section will provide a mathematical description of this evaluation method for uncertainty scores but also estimators in a more general sense.

\begin{figure}[!hb]
    \centering
    \includegraphics[width=0.5\textwidth]{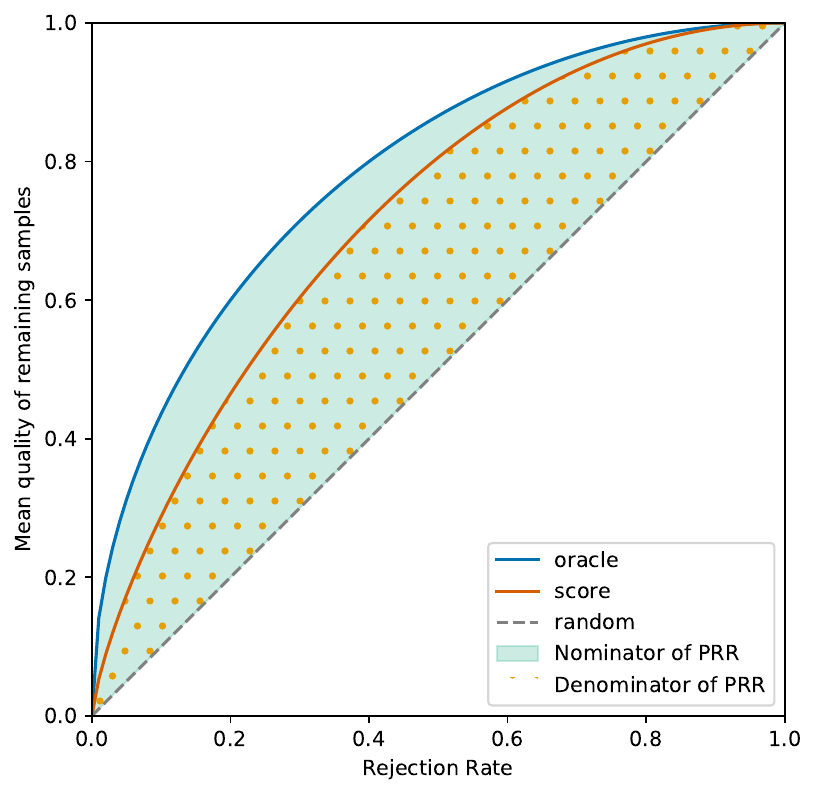}
    \caption{The rejection verification curves of an ideal uncertainty score, a random score and some uncertainty score.
    The blue line represents the cumulative quality of the generations sorted by descending quality, while the orange line represents the cumulative quality of the generations sorted by ascending uncertainty.}
    \label{fig:rv_curves}
\end{figure}

\noindent For each prompt $p_i$, we have a reference $r_i\in \mathcal{A}^*$ for the generation the model is supposed to produce.
Ideally, $s_i$ and $r_i$ should be equal semantically.
We use a semantic similarity measure to determine their similarity.\\
For the sake of simplicity, we write $q(g_i) = sim(g_i, r_i)$ in a simplified form, as the similarity to the reference is considered the \textit{quality} of the generation.\\\\
\noindent This gives us a framework to evaluate the quality of a prediction, based on the generation and the reference.
In this case, the predictor is an uncertainty score.

\noindent We will now sort the generations in two different ways.
Once we sort by descending quality and once by ascending uncertainty.
This is done to later find out how well the predictor aligns with the ground truth, so in our case the uncertainty score and the quality of the generations, respectively.
The two sorted sequences of samples will then allow us to define the PRR\@.

\begin{enumerate}
    \item \textbf{Sorting by descending quality}:
    We define a permutation $\tau:[n]\to [n]$ so that
    \begin{align*}
        \tau(i)<\tau(j) \iff q(g_i) \geq q(g_j),\quad \forall i,j\in [n].
    \end{align*}
    Then, $q(g_{\tau^{-1}(i)})\geq q(g_{\tau^{-1}(i)})$ for any $i<j$, where $i,j \in [n]$.
    
    \item \textbf{Sorting by ascending uncertainty}: In an analogous way, we define a permutation $\sigma:[n]\to [n]$, so that for an uncertainty score $u:\RR^{N\times l}\to \RR_{\geq0}$
    \begin{align*}
        \sigma(i)<\sigma(j) \iff u(g_i) \leq u(g_j),\quad \forall i,j\in [n].
    \end{align*}
    Then, $u(g_{\sigma^{-1}(i)})\leq u(g_{\sigma^{-1}(j)})$ for any $i<j$, where $i,j \in [n]$.
\end{enumerate}

\vspace{1em}

\noindent We can define the following curves using the sorting described above.

\begin{align*}
    C_{score}(k) &= \frac{1}{n}\sum_{i=1}^{n-k}q(g_{\sigma^{-1}(i)})\\
    C_{oracle}(k) &= \frac{1}{n}\sum_{i=1}^{n-k}q(g_{\tau^{-1}(i)})\\
\end{align*}

\noindent Let $X$ be a random variable with $p(X=q(g_i))=\frac{1}{n}$ for all $i\in\{1, 2,\dots, n\}$.
\begin{align*}
    C_{random}(k) &= \frac{1}{n}\sum_{i=1}^{n-k} \mathbb{E}(X) = \big(1-\frac{k}{n}\big)\frac{1}{n}\sum_{i=1}^nq(g_i)=\big[-\frac{1}{n^2}\sum_{i=1}^nq(g_i)\big]\cdot k\ +\  \frac{1}{n}\sum_{i=1}^nq(g_i)\\    
\end{align*}

\noindent We now calculate the area under these curves $AUC(C) = \sum_{k=0}^{n} C(k)$.

\begin{align*}
    AUC(C_{score}) &= \frac{1}{n}\sum_{k=0}^{n}\sum_{i=1}^{n-k}q(g_{\sigma^{-1}(i)})\\  
    AUC(C_{oracle}) &= \frac{1}{n}\sum_{k=0}^{n}\sum_{i=1}^{n-k}q(g_{\tau^{-1}(i)})\\  
    AUC(C_{random}) &= \frac{n+1}{2n}\sum_{i=1}^nq(g_i)\\
\end{align*}

\begin{definition}[Prediction Rejection Ratio (PRR)]
For sample generations $g_1, g_2,\dots, g_n$, and the permutations $\tau$ and $\sigma$ defined above, we define the Prediction Rejection Ratio (PRR) as
    \begin{align*}\label{eq:prr}
        \text{PRR} = \frac{AUC(C_{score})-AUC(C_{random})}{AUC(C_{oracle})-AUC(C_{random})}.
    \end{align*}
\end{definition}

\noindent The PRR is close to $1$ for an uncertainty score that is strongly correlated to the quality of a generation and near $0$ for a score that is close to random.
For a score that performs worse than the random score, the PRR takes negative values.

\end{appendices}

\end{document}